\documentclass[onefignum,onetabnum]{siamonline250211}
\usepackage[T1]{fontenc}
\usepackage{lmodern}
\usepackage{booktabs,amssymb}
\hypersetup{pdftitle={The Price of Missing Labels under Routed Binary Readout},
pdfauthor={Roberto Fern\'andez-Barrios, Iker Pastor-L\'opez, Rub\'en L\'opez De Juan, Pablo Garc\'ia Bringas}}
\headers{Missing labels under routed binary readout}{R. Fern\'andez-Barrios et al.}
\title{The Price of Missing Labels under Routed Binary Readout\thanks{An earlier single-detector manuscript (IT-26-1682) was declined by
\emph{IEEE Transactions on Information Theory}. Section~1 describes the
overlap with our unpublished single-detector revision. Both texts are supplied as related material.}}
\author{\href{https://orcid.org/0009-0003-5312-2634}{Roberto Fern\'andez-Barrios}\thanks{Faculty of Engineering, University of Deusto, Avda. de las Universidades 24, 48007 Bilbao, Spain. Corresponding author (\email{roberto.fernandez.b@deusto.es}).}
\and \href{https://orcid.org/0000-0002-3068-6248}{Iker Pastor-L\'opez}\thanks{Faculty of Engineering, University of Deusto, Bilbao, Spain.}
\and \href{https://orcid.org/0009-0002-0445-9030}{Rub\'en~L\'opez~De~Juan}\thanks{University of Deusto, Spain (\email{ruben.l@deusto.es}).}
\and \href{https://orcid.org/0000-0003-3594-9534}{Pablo~Garc\'ia~Bringas}\footnotemark[3]}
\newcommand{\E}{\mathbb E}
\newcommand{\Prb}{\mathbb P}
\newcommand{\CO}{C_{\mathrm O}}
\newcommand{\CJ}{C_{\mathrm J}}
\newcommand{\Ber}{\operatorname{Bern}}
\newcommand{\Bin}{\operatorname{Bin}}
\begin{document}
\maketitle
\begin{abstract}
We study a finite population with two equal strata, preparation probabilities
$3/4$ and $1/4$, and public routing probabilities. Binary detectors can
be calibrated separately and have error rates at most $1/8$. Labels can
be reused. We test expected accuracy at least $94/128$ against accuracy
at most $92/128$, with error at most $1/20$ in each promised world.
A row condition lets us synthesize a bit whose bias preserves both
closed decision regions using at most one measurement and a bounded number
of label draws. Suppose each detector receives equal
mass from both strata. For this class the worst-case threshold on the
ratio of each routing weight to its column mean is seven. Below seven a uniform
budget exists. At seven the first bit can
require linearly many purchases in expectation from an empty cache. Above seven
some designs preclude such a bit even with free labels. Up to and including seven
a computer-assisted scalar lemma identifies the minimax cost with free labels.
For each fixed bound below seven, the ideal minimax excess over this cost
is of order $\lambda$, the label price, uniformly in population size and
detector count. The constants can be large. Our rational implementation
retains a small additive cost tolerance. Imbalance
can raise the oracle cost even at a ratio of two. Rational certificates give
budgets of ten and twenty-two draws for two subclasses. The threshold concerns
only the specified bit with at most one measurement.
\end{abstract}

\section{Introduction}
Suppose that a fixed prediction rule sends each item to a randomly chosen
detector. We know the routing probabilities, can calibrate each detector and
can buy ground truth for individual items. The realized route of a prediction
is hidden. An auditor must decide whether the expected accuracy clears a
specified level or falls below a second one. How much more does the auditor
need to spend than a competitor who already knows all the labels?

A simple procedure draws a uniform item, buys its label and compares it
with a fresh prediction. The agreement indicators from independent draws
are independent Bernoulli variables at the accuracy of interest, even when
labels are cached. A fixed sample size depending only on the gap and risk
suffices by the variance bound at the midpoint. This argument controls total
cost but leaves a potentially fixed measurement overhead as labels become cheap.
To bound the excess we must compare with the \emph{optimal} measurement cost.

Our approach uses two reductions with different purposes. In the forward
direction a selector turns label draws and at most one calibration into a
virtual observation for a particular scalar test. It may change the bias,
provided it stays on the correct side of both closed boundaries. A shift away
from the middle pays for the error of sampling the labels. Signed coefficients
can be realized by occasionally complementing a calibration. In the reverse
direction a pair of physical worlds forces a measurement cost on every auditor.
We show that its more expensive endpoint also forces purchases. A different
simulation explains how routing imbalance can invalidate the oracle identity.

Our unpublished single-detector revision established the scalar lemma,
the oracle identity and the common lower-bound world in that model,
with an upper bound using 160 label draws per bit. Here the row criterion
and its sharp balanced-class threshold (Sections~3--4) address multiple
detectors. Section~5 transfers the cost argument and gives a separate
oracle obstruction. Section~6 also improves the certified single-detector
coefficient. The agreement procedure above works at any concentration
with different scalar cutoffs. The threshold is specific to \eqref{eq:bit}.

\subsection{Connections}
Active testing uses selected labels to estimate predictive performance
\cite{Kossen2021}. Controlled sensing allows action-dependent costs in
sequential testing \cite{NitinawaratVeeravalli2015}. Here one resource
reveals a persistent coordinate, while every observation of the other kind
is fresh. We ask for a finite-risk difference of minimax values. Comparisons
of experiments under sequential sampling \cite{LiLiu2026} motivate asking
which simulations also preserve expected resource use.

Finite coin simulation via Bernstein coefficients is classical
\cite[Theorem 2.3]{GoyalSigman}. Decision trees and Bernstein monomials also
appear in combinatorial Bernoulli factories \cite[Section 2]{Niazadeh2024}.
Here even the conditional coefficient after a given number of mismatches
has to be implemented with the \emph{observed rows} and one remaining
measurement. The convex geometry of binary postprocessing
\cite[Section 2]{BertschingerRauh} and the coupling until a hidden set
is hit in coverage audits \cite[Section 4.5]{AnthonyNobari2026} supply
related tools. Our converse uses equality on a supporting line to exclude
a specific output map for every hidden set. This constrains the purchases
on both continuations of a single measurement.

The scalar argument follows work on minimizing duration at a specified
distribution under two error constraints \cite{Lorden1980} and the modified
Kiefer--Weiss strategy of checking where the worst duration occurs
\cite{NovikovNovikovFarkhshatov2022}. Appendix~\ref{s2.-scalar-minimax-closure}
gives the instance-specific proof, including attainment at the required
errors. This separation lets us change the routing design without solving
a new scalar problem each time.

\section{Public routes and the decision problem}\label{sec:contract}
A design specifies $n\in64\mathbb N$, $n>0$, two public strata of size
$n/2$ and $G\ge1$ detectors. Preparation probabilities $q_i$ are $3/4$
in the high stratum and $1/4$ in the low one. The public matrix
$W\in\mathbb Q_+^{n\times G}$ has row sums one and no empty column.
The design stays fixed. A world consists of fixed binary labels $y_i$
and arbitrary rates $z=(a_1,b_1,\ldots,a_G,b_G)\in[0,1/8]^{2G}$.
The following table exhausts the observations.
\begin{center}
\begin{tabular}{@{}lll@{}}
\toprule
Request & Returned value & Cost \\
\midrule
Label $i$ & $y_i$ exactly & $\lambda$ once, then free\\
Calibration $(g,0)$ or $(g,1)$ & $\Ber(a_g)$ or $\Ber(1-b_g)$ & $1$ each time\\
Inference $i$ & $\Ber(p_i^{\rm out})$ & $1$ each time\\
\bottomrule
\end{tabular}
\end{center}
Here $0<\lambda\le1$ and
\[
 p_i^{\rm out}=\sum_g W_{ig}\big[a_g+(1-a_g-b_g)q_i\big].
\]
An inference draws a route from row $i$ and independently prepares a
$\Ber(q_i)$ input. Only the detector output is visible. Every measurement
(calibration or inference) has the stated law conditional on the entire
past and the chosen action. This assumes stationary memoryless readout.
The prediction uses one shot. Auditing it repeatedly does not change the
target, the expected accuracy
\[
 A=\frac1n\sum_i \big[y_i p_i^{\rm out}+(1-y_i)(1-p_i^{\rm out})\big].
\]
Write $H=3/2-2A$, $p_0=1/32$, $p_1=1/16$, and $\alpha=1/20$.
Decision 0 is required when $A\ge94/128$ ($H\le p_0$) and decision 1
when $A\le92/128$ ($H\ge p_1$). The union is the promise $\Theta$.
There are no requirements off the promise.

A common rule uses the observed history, arithmetic and free independent
private randomness. It can decide initially or run for an unbounded time.
In each promised world it must decide almost surely, have finite expected
cost and err with probability at most $\alpha$. Let $N_M$ count measurements
and $N_L$ count distinct purchases. The oracle starts with all labels free
and has the same measurement actions. For each fixed design define
\[
 \CO=\inf_{\pi\in\Pi_{\rm O}}\sup_{\theta\in\Theta}\E_\theta^\pi N_M,\qquad
 \CJ=\inf_{\pi\in\Pi_{\rm J}}\sup_{\theta\in\Theta}
 \E_\theta^\pi(N_M+\lambda N_L),\qquad R=\CJ-\CO,
\]
where the two classes impose the preceding requirements with their
respective access. Design and price arguments are suppressed.

\subsection{The one-bit problem}
A selector starts with an empty cache and returns a bit almost surely
using at most one measurement. It can buy labels adaptively before and
after that measurement. Its bias $p_*$ must satisfy
\begin{equation}\label{eq:bit}
 H\le p_0\ \Longrightarrow\ p_*\in[0,p_0],\qquad
 H\ge p_1\ \Longrightarrow\ p_*\in[p_1,11/32].
\end{equation}
A draw of an index need not entail a purchase. A budget of $m$ draws
with replacement entails at most $m$ distinct purchases.
For an independent identically distributed (IID) Bernoulli stream of
bias $p\in D=[0,p_0]\cup[p_1,11/32]$, let $T_D$ be the infimum of
worst expected duration for deciding the interval (0 for the lower one)
under the same resolution, integrability, randomization and risk requirements.
Let $T_{\rm pair}$ use only $\{p_0,p_1\}$. Initial stopping is allowed.
We write $T=T_{\rm pair}$ and prove $T_D=T$ in the appendix.

\subsection{From routes to rows}\label{sec:rows}
Let $s_i=1$ in the high stratum and $-1$ in the low one. The nominal label
is $(1+s_i)/2$. Let $D_i$ indicate a mismatch with it. For a known route $g$
the nominal accuracy is $3/4+(a_g-3b_g)/4$ in the high stratum
and $3/4+(-3a_g+b_g)/4$ in the low one. Flipping the label at nominal
accuracy $u$ adds $(4u-2)/n$ to $H$. Averaging over routes gives
\begin{align}
 H&=h+\frac1n\sum_i D_i(1+v_i\cdot z),\qquad h=w\cdot z,\label{eq:rows}\\
 (w_{ga},w_{gb})&=\frac1n\sum_i W_{ig}(1/2-s_i,1/2+s_i),\nonumber\\
 (v_{i,ga},v_{i,gb})&=W_{ig}
 \begin{cases}(1,-3)&s_i=1,\\(-3,1)&s_i=-1.\end{cases}\nonumber
\end{align}
All coordinates of $z$ are available as \emph{means} of actions. Use the
raw calibration of zero and the complement of the calibration of one.

Write $\bar W_g=n^{-1}\sum_i W_{ig}$. A design is \emph{balanced} if each
column has equal high and low totals. Then $w_{ga}=w_{gb}=\bar W_g/2$.
For $K\ge1$ let $\mathcal B_K$ contain all balanced designs satisfying
$W_{ig}\le K\bar W_g$ at every entry, over all admissible $n,G$.
Columns may overlap. At $K=1$ all rows agree, and $G=1$ recovers a single
detector.

Routing can matter even for identical stratum mismatch counts. Take two
equal balanced deterministic groups, $n=64$, and only $b_1=1/15$ nonzero.
A single high mismatch in group 2 gives $H=1/60+1/64>p_0$, in the gap.
In group 1 it gives $1/60+1/80<p_0$. More generally, on an open box
of small rates with nominal labels the constant and the $2G$ calibration
means are linearly independent as functions of the world. One measurement
of a single detector, even after reparameterization and randomized
postprocessing, yields probabilities in a span of dimension at most three.
Thus for $G>1$ a change of coordinates cannot reproduce the action family
at this measurement budget.

\section{A sufficient criterion on observable actions}\label{sec:construct}
The next argument uses only the action means, the contrast expansion and
label access. It permits additional actions that the selector ignores.
For a scalar $a$ let $a^\pm=\max(\pm a,0)$.

\begin{theorem}[Row criterion]\label{thm:rows}
Suppose fresh unit actions, publicly recoded into bits, have means
$z_j\in[0,1/8]$. Buying label $i$ reveals its fixed mismatch $D_i$.
Suppose \eqref{eq:rows} holds with public rational rows and weights,
$w\ge0$, $\sum_jw_j=1$, and for each row
\begin{equation}\label{eq:condition}
 \sum_j v_{ij}=-2,\qquad \sum_j v_{ij}^-\le3,\qquad
 v_{ij}^-\le6Kw_j\quad\text{for all }j,\qquad 1\le K<7.
\end{equation}
Then \eqref{eq:bit} is achievable with at most one measurement and a
finite number $m(K)$ of label draws independent of both dimensions,
the labels and the means. In particular this holds on $\mathcal B_K$.
\end{theorem}
\begin{proof}
For routes the negative row mass is three and
$v_{i,gj}^-\le3W_{ig}\le6Kw_{gj}$ for either coordinate $j=a,b$
under balance. In general let $E=n^{-1}\sum_iD_i$ and, for $E>0$, let $v$
be the average row among true mismatches. Then
\[
 H=h+Ed,\qquad d=1+v\cdot z\in[5/8,9/8],
\]
since the positive mass of a row is at most one. For $E=0$ set $v=0,d=1$.

\emph{Mass available for complements.}
For any convex average $u$ of rows and $0\le x\le1$ let $b=w+xu$,
$N=\sum_j b_j^-$. Each negative contribution is at most
$u_j^-(x-1/(6K))_+$, so
\begin{equation}\label{eq:mass}
 N\le3(x-1/(6K))_+,\qquad \sum_j b_j=1-2x.
\end{equation}
The critical fraction is $e=p_0/(1-1/8)=1/28$.
At $x=e$, $K<1/(4e)=7$ gives $N<e$. Consequently
$e+b\cdot z\ge e-N/8>p_0$. Taking $u=v$ when $E>0$ and using
$d>0$ shows $E<e$ in the low region.

\emph{Construction.}
One may replace an irrational bound by a fixed larger rational below
seven. Define
\[
 c=3/64,\qquad t=\min\{1/8,(e+1/(4K))/2\},\qquad
 \rho=\min\{1,1/(2Kt)-2\}.
\]
Thus $t>e$, $\rho>0$, and \eqref{eq:mass} implies $N\le(1-\rho)x$
for $x\le t$. Draw $m$ independent uniform indices with replacement.
Purchase on cache misses. Let $x$ be the observed mismatch fraction
and $u$ the average of the observed mismatch rows, counting repeats.
Use $u=0$ when $x=0$. If $x>t$, return a private $\Ber(1/3)$ bit.
Otherwise form $b,N$ as above and choose one output as follows.
\begin{center}
\begin{tabular}{ll}
\toprule
Output & Probability \\
\midrule
Direct bit $j$ & $(1+\rho x)b_j^+$\\
Complement of bit $j$ & $(1+\rho x)b_j^-$\\
One & $(1+\rho x)(x-N)-\rho cx$\\
Zero & $(1+\rho x)(x-N)-\rho(1-c)x$\\
\bottomrule
\end{tabular}
\end{center}
Both constant masses are nonnegative by the bound on $N$.
The sum is one by \eqref{eq:mass}, also at zero. Only the chosen action
is measured. Taking the mean conditional on the draws yields
$(1+\rho x)(x+b\cdot z)-\rho cx$. Paying for complements out of the
two constant masses allows negative coordinates of $b$. For example,
in balanced deterministic groups of shares $1/6,5/6$, if all observed
mismatches are high in the first group, at $x=t=13/336$ one coordinate
of $b$ equals $-11/336$.

\emph{Protection at equality.}
Write $X$ for the random fraction, so $mX\sim\Bin(m,E)$.
Given the positions of the mismatches, their indices are uniform among
the true mismatches. Thus conditioning only on their count gives the same
average row $v$ for a positive count. The mean before cutting, extended
algebraically to $[0,1]$, and the actual mean given $X=x$ are
\[
 J(x)=(1+\rho x)(h+xd)-\rho cx,\qquad
 j(x)=\begin{cases}J(x)&x\le t,\\1/3&x>t.\end{cases}
\]
We have $J'>0$ since $d\ge5/8$ and $\rho c\le c$.
Up to $1/8$, $J\le(9/8)(1/8+9/64)<1/3$, so $j$ is nondecreasing
and bounded above by $1/3$. The output bias is $\E j(X)$ and
\[
 \E J(X)=H+\rho E(H-c)+\rho d E(1-E)/m.
\]
At either boundary the middle term shifts the mean outward by
$\rho E/64$. The remaining term is at most $9\rho E/(8m)$.

On the low side, $\Prb(X>t)\le E/[m(t-e)^2]$ by the variance bound.
On the high side with $E\le1/10$ the cut can hurt only beyond $1/8$,
with probability at most $E/[m(1/8-1/10)^2]$. Since $|j-J|\le3$,
take
\begin{equation}\label{eq:budget}
 r=\min\{t-e,1/8-1/10\},\qquad
 m(K)=\left\lfloor\frac{64}{\rho}
 \left(\frac{9\rho}{8}+\frac3{r^2}\right)\right\rfloor+1.
\end{equation}
For $E>0$ the adverse error is strictly smaller than the outward shift.
For $E=0$ the output mean is exactly $h$. Finally for $E>1/10$ compare
with a binomial fraction at parameter $1/10$ keeping $h,d$ fixed.
The preceding high-side calculation applies since $h+d/10\ge p_1$.
Coupling the draws by common uniforms and using monotonicity of $j$
proves the result. The auxiliary fraction need not describe a realizable
label vector.
\end{proof}

\section{The worst-case threshold for one measurement}\label{sec:seven}
\begin{theorem}[Balanced designs]\label{thm:seven}
Over $\mathcal B_K$, a uniform finite purchase budget for
\eqref{eq:bit} with at most one measurement exists exactly for $1\le K<7$.
At $K=7$ full labels suffice, but for each $n$ divisible by $448$ there
is a design and a nominal world in which every such first bit from an
empty cache requires at least
\[
 \frac{p_0}{14}\left(\frac n{28}+1\right)
\]
expected distinct purchases. For $K>7$ some designs preclude the bit even
with free labels.
\end{theorem}
\begin{proof}
Theorem~\ref{thm:rows} covers $K<7$. At seven use all labels.
For $E\le e=1/28$, \eqref{eq:mass} gives $N\le E$ at $x=E,u=v$.
Use the selector masses with $\rho=0$ without cutting. This gives
bias $H\le1/8+9e/8<11/32$. For $E>e$, comparison at $e$ gives
$H>p_0$ since $e-N/8\ge p_0$ there and $d>0$. A private $\Ber(1/3)$
bit then suffices.

\emph{What a single measurement can implement.}
Fix the labels and expose a private tape, leaving the measured error
bit random. For an inference also expose the simulated route and
preparation on this tape. Conditional on them, return the prepared bit
exclusive-or the corresponding calibration error. This gives the prescribed
inference law without revealing either private draw to the rule.
A raw calibration of one likewise complements its error bit.
Before the observation the coordinate is determined by labels and tape.
Unfold \emph{both} continuations, including all adaptive purchases and
private choices up to output. A binary function of one bit is a constant,
the bit itself or its complement. Hence every resulting bias is a convex
mixture of $0,1,z_j,1-z_j$, with weights independent of $z$ for fixed labels.
A rule that skips measurement contributes a constant. Null continuations
can be completed arbitrarily. In the pairs below each coordinate has both
outcomes of positive probability in at least one of the two worlds, so both
continuations terminate for almost every tape. We use a common tape across
label vectors, including randomness for each possible continuation.

\emph{A supporting line.}
Take two deterministic groups, each balanced, with population fractions
$f=1/7$ and $1-f$. The first has $2en$ high indices. Reverse an arbitrary
set $S$ of $en$ of them. In $H=e+b\cdot z$ the coefficient of $b_1$
(the first detector's second rate) is $-N=f/2-3e=-e$.
The remaining coefficients are positive with sum $P=1-2e+N=1-e$.
In the low world set only $b_1=1/8$ nonzero. In the high world set
$b_1=0$ and all other coordinates to $r_*=(p_1-e)/P=1/36$.
These give $H=p_0,p_1$, respectively. For any implementable pair of
biases $(l,h')$,
\begin{equation}\label{eq:face}
 h'\le r_*+(1-r_*)l/(7/8).
\end{equation}
Indeed, the six generator pairs are
$(0,0),(1,1),(1/8,0),(7/8,1),(0,r_*),(1,1-r_*)$.
Only the fourth and fifth attain equality. At $l=p_0$ the right side is
$p_1$. Thus \eqref{eq:bit} forces equality and excludes the direct $b_1$
map with probability one for \emph{each} $S$.

\emph{A forced map on nominal labels.}
Now remove all reversals. Since $H=w\cdot z$, taking all coordinates
equal first to $p_0$ and then to $p_1$ forces an increase of at least
$p_1-p_0$. Only direct maps achieve this maximum increase. Their weights
form a probability vector. For sufficiently small perturbations of either
sign orthogonal to $w$ about $p_0\mathbf 1$, $H$ stays at $p_0$.
The output bias cannot increase in either direction and equals $p_0$ at
the center. Thus the weights are parallel to $w$ and sum to one, so equal
$w$. The direct $b_1$ map occurs on a set of tapes of mass $1/14$.

\emph{Counting purchases on both branches.}
For each such nominal tape let $Q_0,Q_1$ be the sets of distinct
purchases on the paths for the two possible error bits, each including
the common prefix. If their union misses $S$, the rule sees the same labels
along both paths after reversing $S$. Induction through the requests then
preserves the selected coordinate and its direct map. For any fixed $S$
this has zero tape probability by \eqref{eq:face}. Since there are only
finitely many $S$, almost surely the union must hit every such set.
It therefore contains at least $en+1$ of the $2en$ high indices in the
first group. A pathwise budget $m$ must satisfy $2m\ge en+1$.
At the nominal rates $p_0\mathbf 1$, each branch has conditional probability
at least $p_0$. Conditional expected purchases on this tape are at least
$p_0(|Q_0|+|Q_1|)\ge p_0(en+1)$. Integrating over the forced tapes proves
the expectation bound. No independence of purchases and outcome is needed.

\emph{Beyond seven.}
Choose rational $2e<f<1/7$ sufficiently near $1/7$ that $1/f\le K$,
and an admissible $n$ making the group and reversal counts integral.
The other ratio $1/(1-f)$ is smaller. Now $N>e$ and $P>1-e$.
The low world has $H<p_0$ and the high one still has $H=p_1$ with
$r_*<1/36$. The same generators satisfy \eqref{eq:face}, whose right
side at $p_0$ is strictly less than $p_1$. This excludes even an
all-label selector.
\end{proof}

\section{Sequential cost and the oracle}\label{sec:anchor}
Set $k=\lceil n/30\rceil$. For integral $0\le j\le n$ define
$h_n(j)=1-\binom{n-j}{k}/\binom nk$, with a zero numerator if $n-j<k$.
Extend by linear interpolation, write
$g_n(u)=\inf\{x\in[0,n]:h_n(x)\ge u\}$ and set
$d_n=(19/20)g_n(18/19)$.

\begin{theorem}[Price of missing labels]\label{thm:price}
For every routed design satisfying Theorem~\ref{thm:rows} and every
$0<\lambda\le1$,
\begin{equation}\label{eq:excess}
 \lambda d_n\le R\le\lambda\min(n,m(K)T),\qquad \CO=T.
\end{equation}
One can use any smaller certified draw budget in place of $m(K)$.
For every design in $\mathcal B_7$ the oracle identity and lower bound
still hold, with upper bound $n\lambda$.
\end{theorem}

For each \emph{fixed} $1\le K<7$, $R=\Theta(\lambda)$ uniformly in
$0<\lambda\le1$, $n,G$ and $W\in\mathcal B_K$, with constants $96/5$
and $m(K)T$. Indeed $h_n(x)\le kx/n$ implies $d_n\ge9n/(10k)$.
At $n=64$ this last bound is $96/5$, and for $n\ge128$,
$k\le n/30+1\le3n/64$. The upper constant from \eqref{eq:budget}
diverges as $K$ approaches seven. For example, the general formula
gives $307{,}273$ draws at $K=1$ and $140{,}894{,}281$ at $K=6$.
In the latter case its upper bound remains $n\lambda$ even at $n=10^9$.
Section~6 gives much shorter certificates for $K\le2$.

\begin{proof}
Appendix~\ref{s2.-scalar-minimax-closure} shows that an initial mixture
of at most three scalar tests attains $T_D=T$ and that \emph{every}
valid resolving integrable pair test satisfies $\E_{p_0}N\ge T$.
Both statements use the fixed endpoints, domain and risk in
Section~\ref{sec:contract}.

\emph{Forward simulation.}
At a fixed world, condition just before a request on the full past,
including the cache and the scalar component. On each call run the
selector afresh, using the cache only to answer its label requests.
Fresh draws are IID uniform,
a cache hit returns the same fixed label as a purchase, and the selector's
private randomness and any measurement are fresh. Thus the conditional
law is always $\Ber(p_*)$ for the same world-dependent $p_*$. Only
the bits and independent scalar randomness govern the scalar decisions
and stopping. Induction therefore gives the law of the stopped IID
experiment, including paths where no measurement is made on a request.
It inherits almost sure resolution and the risk bound without an extra
error allowance. For $N_s$ requests,
\[
 N_M\le N_s,\qquad N_L\le\min(n,m N_s).
\]
Consequently a scalar worst duration $V$ yields joint expected cost at
most $V+\lambda\min(n,mV)$ in every promised world. With free labels
the attaining test gives $\CO\le T$. At seven use the all-label rule
of Theorem~\ref{thm:seven} and pay at most $n\lambda$ once.

\emph{Reverse simulation for arbitrary routes.}
In world $\theta_j$ take nominal labels and all rates $p_j$, so
$H=p_j$ because the entries of $w$ sum to one. Simulate any competitor
on this pair using one fresh scalar bit per measurement. Calibrating one
complements the bit, calibrating zero returns it, and inferring takes its
exclusive-or with a fresh private preparation of probability $q_i$.
Answer label requests from the common nominal vector while maintaining
the competitor's information, cache and cost history. Every conditional
law agrees, so the resulting pair test has the same risks and duration
$N_M$. It may stop initially. The unilateral scalar inequality forces
$\E_{\theta_0}N_M\ge T$ for each competitor of either class. This proves
the oracle identity wherever the matching forward simulation applies.

\emph{Purchases at the very same endpoint.}
Keep the detector rates of $\theta_0$ and reverse any $k$ labels.
Nominal accuracy per index is $47/64$, so accuracy falls by
$15k/(32n)\ge1/64$. Decision 1 is now required. Couple a joint
competitor until it touches that set or decides. Measurements have
unchanged laws, and all prior label replies are identical. In $\theta_0$
write $B$ for decision 0, $s=\Prb_{\theta_0}(B)\ge19/20$ and $M=N_L$.
Averaging the alternative error constraint over a uniform independent
$k$-set gives
\[
 \E_{\theta_0}[\mathbf 1_B(1-h_n(M))]\le1/20.
\]
Indeed conditional on the nominal path the avoidance probability is exactly
$1-h_n(M)$. The increments of $h_n$ are
$\binom{n-j-1}{k-1}/\binom nk$, hence nonincreasing. Conditional Jensen
gives $h_n(\E_{\theta_0}[M\mid B])\ge1-\alpha/s$ and
\[
 \E_{\theta_0}M\ge s g_n(1-\alpha/s)\ge d_n.
\]
Adding both obligations for this competitor at $\theta_0$ before
optimizing proves $\CJ\ge T+\lambda d_n$ for every design.
Subtracting the \emph{identified} oracle value and applying the upper
construction proves \eqref{eq:excess}.
\end{proof}

\subsection{Rational implementation}
The scalar bounds and rational mixture in the appendix give
\begin{equation}\label{eq:bracket}
 \ell_T=\frac{52467170135279}{200000000000}\le T\le
 U=\frac{262335850819}{10^9}.
\end{equation}
For a selector with draw budget $m$ the resulting executable policy
$\pi_{\rm rat}$ satisfies
\begin{equation}\label{eq:rational}
 \sup_{\theta\in\Theta}\E_\theta^{\pi_{\rm rat}}(N_M+\lambda N_L)-\CO
 \le\delta+\lambda\min(n,mU),\qquad
 \delta=U-\ell_T=1.42605\cdot10^{-7}.
\end{equation}
The tolerance concerns cost only. Risk remains at most $1/20$. This
estimate alone does not give a bound proportional to $\lambda$ as
$\lambda\downarrow0$. The ideal statement uses attainment. The rational instructions specify
a policy for every rational selector above. The companion implements
the short rules of Section~6 for balanced designs with $K\le2$ and the
earlier 160-draw benchmark. It does not implement the general bound
\eqref{eq:budget} or the all-label rule at seven.

\subsection{An independent obstruction from imbalance}
\begin{proposition}\label{prop:imbalance}
For arbitrary routes let $L=\sum_j w_j^-$ in \eqref{eq:rows}. Then
$\CO\ge(1+L)T$. Hence $\CO=T$ requires each stratum's total in each
column to be at most three times the other total.
\end{proposition}
\begin{proof}
The positive weights sum to $1+L$. With nominal labels set the rates
of nonpositive weight to zero and those of positive weight to
$p_j/(1+L)$ in world $j=0,1$. These rates lie in the box and give
$H=p_j$. Simulate an oracle competitor from the scalar pair. After it
chooses each measurement, toss a fresh private coin of mean $1/(1+L)$.
On heads consume one scalar bit, on tails use zero. This simulates the
error at any positive-weight coordinate. For any other coordinate discard
even a consumed bit and use zero. Complement for calibration of one.
For inference privately draw the route and preparation, then use the
corresponding calibration. Neither the coin nor the discarded bit is
shown to the competitor.

The simulated history has the required conditional laws even across
several actions without a scalar draw. The scalar rule can decide before
its first draw and is resolving and integrable since its duration
$N\le N_M$ counts \emph{all} consumed bits. Summing over reached
measurement requests, before the next coin is drawn, gives
\[
 \E_{p_0}N=\sum_{i\ge1}\Prb_{\theta'_0}(N_M\ge i)/(1+L)
          =\E_{\theta'_0}N_M/(1+L),
\]
where $\theta'_0$ is the new low world. Conditioning on the final count
would not justify this step. The unilateral scalar bound proves the claim.
For high and low column totals $H_g,L_g$ the weights are
$(3L_g-H_g,3H_g-L_g)/(2n)$, giving the necessary condition.
\end{proof}

Route the high stratum to detector 1 and the low stratum to detector 2.
Then $w=(-1,3,3,-1)/4$. The largest ratio to the column mean is two,
yet $\CO\ge3T/2$. This also rules out a one-measurement selector there
by forward simulation. The converse implication has not been shown.
A larger oracle lower bound cannot be subtracted from the joint lower
bound to infer the same excess. For arbitrary routes $0\le R\le n\lambda$
always follows by emulation in the two directions.

\section{Short selectors by rational certification}\label{sec:short}
The uniform construction spends many draws on a variance bound. At moderate
concentrations we can instead impose the boundary inequalities directly.
This changes only the selector.

\begin{proposition}[Two finite certificates]\label{prop:short}
Under the row assumptions of Theorem~\ref{thm:rows}, $m=10$ suffices for
$K=1$ and $m=22$ for $K\le2$. Each budget counts draws from the entire
population per requested bit.
\end{proposition}
\begin{proof}
Use the same sampling scheme and empirical mismatch row $u$ as in
Theorem~\ref{thm:rows}. For $k$ mismatches choose the constant one with
mass $A_k$, the constant zero with mass $1-A_k-B_k+2C_k$ and the direct
error bits with weights $B_kw+C_ku$. Table~\ref{tab:short} specifies the rule.
\begin{table}[htbp]
\caption{Integer entries for the short selectors. Divide the last three
columns by $10^5$. Use $(0,1,0)$ at $k=0$ and $(11/32,0,0)$ at every
other omitted count, both without scaling.}\label{tab:short}
\centering
\begin{tabular}{ccrrr}
\toprule
$m$ & $k$ & $10^5 A_k$ & $10^5 B_k$ & $10^5 C_k$\\
\midrule
10 & 1 & 9526 & 111770 & 10648 \\
10 & 2 & 22079 & 116880 & 19480 \\
\midrule
22 & 1 & 4338 & 105344 & 4841 \\
22 & 2 & 8575 & 109709 & 9142 \\
22 & 3 & 15184 & 101778 & 8481 \\
22 & 4,5 & 25000 & 90000 & 7500 \\
\bottomrule
\end{tabular}
\end{table}
All triples are nonnegative and satisfy
\[
 B_k\ge6KC_k,\quad A_k+B_k-2C_k\le1,\quad
 A_k+(B_k-2C_k)/8\le11/32.
\]
Thus all weights are feasible even with repeated indices, since
$u_j^-\le6Kw_j$ and $\sum_j u_j=-2$ when $k>0$. At zero $C_0=0$.
The last inequality bounds the conditional bias from above.

With $\beta_{m,k}(E)=\binom mk E^k(1-E)^{m-k}$, averaging given $k$ gives
\[
 F(E,h,d)=\sum_{k=0}^m\beta_{m,k}(E)[A_k+B_k h+C_k(d-1)].
\]
This is increasing in $h$ in the weak sense. Since $6Kp_0\le1$,
$w+p_0v\ge0$, whence $h+p_0d\ge p_0$. Thus $E\le p_0$ on the low
side. There $h\le p_0-Ed$. On the high side $h\ge\max(0,p_1-Ed)$.
It suffices to certify nonnegativity in the following four intervals
using the indicated substitutions, including any negative extrapolations.
\begin{center}
\begin{tabular}{ll}
\toprule
Range of $E$ & Polynomial \\
\midrule
$[0,p_0]$ & $p_0-F(E,p_0-Ed,d)$\\
$[0,1/20]$, $[1/20,1/10]$ & $F(E,p_1-Ed,d)-p_1$\\
$[1/10,1]$ & $F(E,0,d)-p_1$\\
\bottomrule
\end{tabular}
\end{center}
Each polynomial is affine in $d$, so we check $5/8$ and $9/8$.

Here are details of the finite arithmetic proof. Express a row as
$\sum_k\beta_{m,k}(E)L_k(E)$, distributing the constant and sign into
each affine $L_k$. In degree $m+1$ add
$(m+1-k)L_k(0)/(m+1)$ to coefficient $k$ and
$(k+1)L_k(1)/(m+1)$ to coefficient $k+1$. This follows by writing
$L_k(E)=(1-E)L_k(0)+E L_k(1)$. Restrict to $[l,r]$ by de Casteljau
subdivision at $r$, then taking the right part of the left piece split
at $l/r$. At each split $t$, recursively replace neighbors $a,b$ by
$(1-t)a+tb$. The first entries and reversed last entries give the
two coefficient vectors by the binomial identity. The resulting basis is
nonnegative and sums to one on the interval.

Exact rational arithmetic in \nolinkurl{checks/verify.py} gives $96$ and
$192$ nonnegative coefficients, respectively ($4\cdot2\cdot(m+2)$), with
four zeros per budget, all at $E=0$. The companion reports the least
positive coefficient for each restriction. A second computation uses
$m+1$ independent choices of the endpoints $l,r$. Conditional on $j$
upper choices, the distinguished draw for $L_k$ is upper with probability
$j/(m+1)$. The remaining $m$ draws give a convolution of two binomial
laws for $k$. Averaging gives coefficient $j$, since choosing the upper
endpoint independently with probability $t$ gives mean $l+t(r-l)$.
This recovers every coefficient directly from Table~\ref{tab:short}.
The search on a grid used to propose the triples plays no role in the proof.
\end{proof}

\subsection{Comparison with stratified sampling}
For a single detector the earlier selector draws 80 indices independently
with replacement in each stratum. For observed mismatch fractions $x_H,x_L$
put $x=(x_H+x_L)/2$. Above $1/6$ return a private $\Ber(1/3)$ bit.
Otherwise use direct error bits with masses
$(1+x)(1+x_H-3x_L)/2$ and $(1+x)(1-3x_H+x_L)/2$,
and constants one and zero with masses $(1+x)x-cx$ and
$(1+x)x-(1-c)x$, where $c=3/64$. The original proof controls a covariance
term and a factorial moment of the cutoff count. The companion retains
that proof and its checks for comparison.

The ideal excess ceilings have the form $\lambda\min(n,mT)$.
From \eqref{eq:bracket}, $10T<2624$, $22T<5772$ and $160T<41974$.
The first admissible sizes with a strict improvement over $n\lambda$
are respectively $2624$, $5824$ and $41984$. For the original detector
the change from $160T$ to $10T$ reduces the certified uncapped coefficient
by a factor of sixteen. Both caps still give $n$ at $n=64$ and $1024$.
This comparison makes no claim about realized savings or speed. The
rational policies in all three cases retain the additive cost tolerance
in \eqref{eq:rational}.

\section{Scope and open questions}
The concentration bound governs the worst design in a balanced class.
It does not classify individual matrices. A sequential policy may use more
measurements, use a different scalar problem or dispense with virtual bits.
In particular, the first-bit lower bound at seven does not imply a linear
purchase cost for all audits. Above seven the balanced counterexample
leaves the oracle value open. For unbalanced designs, nonnegative nominal
weights are necessary for the identity proved here, and sufficiency in
general is unresolved. The joint optimum, the sharp price coefficient and
practical performance remain open. All comparisons use fixed preparation
probabilities, detector bounds, accuracy cutoffs and risk.

\appendix
\section{Scalar minimax closure}\label{s2.-scalar-minimax-closure}

In this appendix $G(\xi,\zeta)$ denotes a dual objective, $H$ a truncation
horizon and $d$ either a terminal decision or a log increment as indicated.
All symbols in this appendix are local to the scalar problem. Let \(P_j\) denote the IID Bernoulli law at \(p_j\), \(j=0,1\).
After \(t\) trials with \(k\) successes the likelihood ratio of \(P_1\) to \(P_0\) is
\(\Lambda_{t,k}=2^k(30/31)^{t-k}\). Write \(G^*=\sup_{\xi,\zeta\ge0}G(\xi,\zeta)\)
for the dual value in \eqref{eq:supplement:S4}.

\begin{lemma}[Exact scalar closure]\label{lem:scalar}
For the scalar experiment of Section~\ref{sec:contract} and the unilateral dual in \eqref{eq:supplement:S4},
\(G^*=T_{\rm pair}=T_D=T\). There is an initial mixture of at most three threshold tests with both errors exactly \(\alpha\), attaining \(T_D\). Every admissible pair test satisfies \(\mathbb E_{p_0}N\ge T\).
\end{lemma}
\noindent\emph{Proof of Lemma~\ref{lem:scalar}.}
We use classical sequential optimization in five steps. The computations confine optimal thresholds for the dual problem to a box and control duration on the full domain. Exact feasibility follows by convex separation.

\subsection{Complete threshold box and uniform tails}\label{s2.1-complete-threshold-box-and-uniform-tails}

Consider all likelihood threshold tests with

\begin{equation}
\begin{aligned}
\ell_s\in[\ell_-,\ell_+]&=[167/3125,5351/100000],\\
h_s\in[h_-,h_+]&=[15027/1000,15059/1000].
\end{aligned}
\label{eq:supplement:S1}
\end{equation}

They continue strictly between thresholds and decide 0 below, 1 above. Also include each convention that continues on equality at either boundary. This enlarged family is needed for compactness. Components need not individually satisfy \(\alpha\). Mixture feasibility will be established separately.

Write \(c=\log 2\), \(d=\log(31/30)\), \(z=\log\Lambda\), and \(m(p)=pc-(1-p)d\). From any active state 180 consecutive zeros force lower absorption, since \(180d>\log(h_+/\ell_-)\). Their probability is at least \((21/32)^{180}\) on $D$. Independent blocks imply a uniform geometric absorption bound, proving integrability before any stopped drift identity is used.

Summing the bounded increments with predictable continuation indicators now gives \(\mathbb E_p(z_N-z)=m(p)\mathbb E_pN\). The exit lies in \([\log\ell_s-d,\log h_s+c]\). Exact logarithm enclosures establish

\begin{equation}
\frac{\log(h_+/\ell_-)+d}{-m(p_{0})}<600,\qquad
\frac{\log(h_+/\ell_-)+c}{m(p_{1})}<600.
\label{eq:supplement:S2}
\end{equation}

The drifts become more favorable away from the endpoints. Thus from \textbf{every active state}, every test in \eqref{eq:supplement:S1} has residual expectation below 600 at every \(p\in D\). Conditional Markov and iteration imply \(P_p(N>1200j)\le 2^{-j}\). Conditioning at $H$ also gives \(\mathbb E_p(N-H)_+\le 600P_p(N>H)\). Equalities at stopping boundaries do not invalidate the zero-block or overshoot arguments.

\subsection{Separate arguments for risks and durations}\label{s2.2-separate-arguments-for-risks-and-durations}

With common uniforms, \(X_t(p)=1\{U_t\le p\}\) makes \(\Lambda _t\) increasing in $p$. If the smaller-$p$ path exits above, the larger-$p$ path cannot previously have exited below while the smaller path was still active. Thus deciding 1 is increasing in $p$, and deciding 0 decreasing. Endpoint errors control the errors over $D$. This observation alone says nothing about monotonicity of duration.

Let \(C_{t,k}\) count length-$t$ words that remain active with $k$ ones. Survival is \(\sum _k C_{t,k}p^k(1-p)^{t-k}\). For \(h_0=400\), exact log bounds give \(\log\ell_-+h_0[-m(p_{0})]>0\) and \(\log h_+-h_0m(p_{1})<0\). Any active state at \(t\ge h_0\) therefore has \(tp_{0}<k<tp_{1}\). Each survival monomial has derivative with the sign of \(k-tp\) for interior $p$. Each monomial increases on \([0,p_{0}]\) and decreases on \([p_{1},11/32]\). Infinite sums preserve these inequalities by nonnegative partial sums and limits, so no differentiation of an unjustified infinite series is needed.

For the prefix \(\mathbb E\min(N,h_0)\), let \(D_{h_0,k}\) sum capped durations over all \(h_0\)-bit words with $k$ ones, including extensions of already stopped words. Its Bernstein coefficients are \(D_{h_0,k}/\binom{h_0}{k}\), and its derivative coefficients are \(h_0\) times consecutive differences. Positive-scale integer arithmetic and de Casteljau restriction to the two parameter intervals certify nonnegative and nonpositive derivative coefficients, respectively.

This finite calculation covers the entire threshold box. Up to \(h_0\) the widest box reaches every state any narrower test could reach. Exactly two reachable ratios cross each threshold interval. Partition each interval at these exact fractions and include the critical points, endpoints, and intervening representatives. The resulting \(7\times 7\) pairs have nine distinct action prefixes. Interior equality conventions agree with adjacent prefixes. No box endpoint is critical. All 400 restricted coefficients on each side have the required sign for each prefix. These are algebraic certificates over intervals, not a grid of parameter values. The supplied independent checker constructs the prefix derivative in the power basis and converts its affine restrictions exactly to Bernstein form. It also enumerates all four equality conventions for the 49 representative pairs (196 cases). At any time, a reduced reachable likelihood has denominator a power of 31, whereas each box endpoint has a nontrivial factor 2 or 5 in its reduced denominator. Consequently no box endpoint can be a reachable equality. Interior equalities are included explicitly. The analytic survival argument covers every later time.

It follows that each box test and each initial mixture satisfies

\begin{equation}
\sup_{p\in D}\mathbb E_pN=\max\{\mathbb E_{p_{0}}N,\mathbb E_{p_{1}}N\}.
\label{eq:supplement:S3}
\end{equation}

The widest box pathwise dominates the stopping times of every narrower test. Its directed profile gives \(\mathbb E_{p_{1}}N<212\). This holds for all box mixtures. The threshold-box certificate stores the exact event fractions, sign summaries for the prefix patterns, and the outer profile. The checker recomputes the coefficients. The proof map identifies the files.

\subsection{Universal lower bound and localization of the dual maximum}\label{s2.3-universal-lower-bound-and-localization-of-the-dual-maximum}

For \(\xi,\zeta\ge 0\) define

\begin{equation}
G(\xi,\zeta)=\inf_\sigma\{\mathbb E_{0}N+\xi P_{0}(d=1)+\zeta P_{1}(d=0)\}-\alpha(\xi+\zeta).
\label{eq:supplement:S4}
\end{equation}

Here $d$ is the decision, $e_j=P_j(d\ne j)$, and $\mathbb E_j$ denotes expectation under $P_j$. The infimum includes all resolving integrable pair tests. Change of measure for \(P_{1}(d=0)\) is obtained by summing finite stopping events under \(P_{0}\) with likelihood \(\Lambda _N\). It does not assume uniform integrability of a stopped likelihood martingale. Every \(\alpha\)-valid test satisfies \(G(\xi,\zeta)\le \mathbb E_{0}N+\xi(e_{0}-\alpha )+\zeta(e_{1}-\alpha )\le \mathbb E_{0}N\). This unilateral inequality is stronger than the minimax lower bound and applies to the nominal world in Section~\ref{sec:anchor}. Allowing free abandonment at a finite horizon relaxes this Lagrangian problem and supplies a lower bound on its value by Bellman recursion.

At the evaluation point below (not asserted to be the maximizer), with horizon 8000, scale \(10^{12}\), \(\xi=116329/200\) and \(\zeta=937697/500\), downward-rounded recursion certifies \(G(\xi,\zeta)\ge \ell_T =52467170135279/200000000000\). Downward terminal approximations and monotone recursion preserve the lower direction. This lower bound covers every original policy, including initial decisions and arbitrary histories.

The function $G$ is concave and upper semicontinuous as an infimum of affine profiles. The outer box test has both errors \(\le \alpha -1/20000\). Its finite cost therefore bounds $G$ above by a constant minus \((\xi+\zeta)/20000\), proving coercivity. A maximum exists. On either axis a free initial decision gives \(G(\xi,0)=-\alpha \xi\) or \(G(0,\zeta)=-\alpha \zeta\). The positive certified lower bound forces every maximum into the interior.

Nine rational box tests give conservative affine upper planes \(c_i+\xi(e_{i0}-\alpha )+\zeta(e_{i1}-\alpha )\). Every maximizer must satisfy all nine planes \(\ge \ell_T\). Their intersection with the positive quadrant is a bounded polygon, also by the strict-risk plane. Exact enumeration of its four vertices places it strictly within

\begin{equation}
\mathcal R=(581.637,581.647)\times(1875.388,1875.395).
\label{eq:supplement:S5}
\end{equation}

The profile and localization certificates store the nine planes, their vertices, and inclusion inequalities. The strict-risk plane guarantees boundedness independently of vertex enumeration.

\subsection{Bellman verification against every competitor}\label{s2.4-bellman-verification-against-every-competitor}

For likelihood initialized at \(x\ge 0\), the infinite value satisfies

\begin{equation}
\begin{gathered}
V(x)=\min\{\zeta x,\xi,Q(x)\},\\
Q(x)=1+\frac{31}{32}V\!\left(\frac{30x}{31}\right)+\frac1{32}V(2x).
\end{gathered}
\label{eq:supplement:S6}
\end{equation}

Under \(P_0\), after any history the two possible next likelihoods and their probabilities depend only on the current likelihood. Stopping costs there are \(\zeta x\) and \(\xi\). Randomizing among three actions cannot beat their minimum. Backward induction therefore bounds arbitrary history-dependent rules. Define \(V_H^-\) with free abandonment at $H$, and \(V_H^+\) with terminal decision cost \(\min(\xi,\zeta x)\). Truncating any integrable randomized competitor at $H$ and waiving its outstanding terminal penalty can only lower its cost. Thus every \(V_H^-\) bounds the unrestricted value from below. \(V_H^+\), attained by a finite test, bounds it from above. The increasing lower sequence has a finite limit \(V\le\min(\xi,\zeta x)\). Finite-horizon values are infima of affine functions of \(x\) with nonnegative slopes and hence are increasing and concave. The limit retains these properties and satisfies \eqref{eq:supplement:S6} by passage through the finite minimum and the two successors. We identify it with the unrestricted value below by constructing an attaining rule.

The strict margins in Table~\ref{tab:bellman} apply on the whole rectangle \eqref{eq:supplement:S5}:

\begin{table}[t]
\caption{Strict Bellman margins over the complete multiplier rectangle.}\label{tab:bellman}
\centering
\begin{tabular}{llll}
\hline
Required action & Probe $x$ & Corner $(\xi,\zeta)$ & Margin (in \(10^{-12}\)) \\
\hline
Stop 0 & 0.05344 & (581.637,1875.395) & $2941087173$ \\
Continue, low side & 0.05351 & (581.647,1875.388) & $1253534649$ \\
Continue, high side & 15.027 & (581.637,1875.395) & $23938477731$ \\
Stop 1 & 15.059 & (581.647,1875.388) & $38307162589$ \\
\hline
\end{tabular}
\end{table}

Each last-column integer is multiplied by \(10^{-12}\). For stopping probes use a downward bound on $Q$ minus the cheaper terminal cost. For continuation use that terminal cost minus an upward bound on $Q$. The former uses free finite-horizon terminal values. The latter uses real terminal decisions. Small omitted upper states are replaced by \(1/10^{12}\) only after verifying their exact terminal cost is no larger. Terminal arithmetic uses auxiliary scale \(10^{60}\). All other divisions round in the stated direction. Table~\ref{tab:bellman} reports the archived margins. The supplied checker recomputes them without omitted states, using directed 70-digit decimal operations for the terminal inputs and integer recursion at scale \(10^{18}\). Each recomputed margin is at least the tabulated lower bound.

To extend the corner calculations, \(Q-\zeta x\) increases with \(\xi\) and decreases with \(\zeta\), whereas \(Q-\xi\) decreases with \(\xi\) and increases with \(\zeta\). For example \(V-\zeta x\) is the infimum of \(\mathbb E_{0}N+\xi e_{0}+\zeta x(e_{1}-1)\). The finite relaxed profiles still have errors in $[0,1]$. Taking limits and using \(\mathbb E_{0}\Lambda _{1}=1\) yields the asserted monotonicities for $Q$. Thus the four inequalities hold for every point of \eqref{eq:supplement:S5}, not merely its corners.

Concavity, monotonicity, \(V(0)=0\), and \(V\le \min(\zeta x,\xi)\) imply that contact with \(\zeta x\) is an initial interval and contact with \(\xi\) a final interval. The probes place their boundary points strictly inside \eqref{eq:supplement:S1}. Between them continuing is optimal in \eqref{eq:supplement:S6}. At the boundaries either fixed tie convention is permitted by continuity of $Q$. The resulting test lies in the certified box, so its stopping time is integrable throughout $D$.

Iterating \eqref{eq:supplement:S6} along this policy up to \(N\wedge m\) gives \(V(1)=\mathbb E_{0}(N\wedge m)+\mathbb E_{0}V(\Lambda _{N\wedge m})\). Since \(V\le \xi\) and $N$ is integrable, dominated and monotone convergence, followed by change of measure on finite stopping events, give \(V(1)=\mathbb E_{0}N+\xi e_{0}+\zeta e_{1}\). This attains the universal lower value. The restriction to thresholds applies only to the attaining policy constructed here.

\subsection{Exact feasibility by convex separation}\label{s2.5-exact-feasibility-by-convex-separation}

The set $\mathcal K$ of profiles \((\mathbb E_{0}N,e_{0},e_{1})\) of all box tests, including tie variants, is compact. For a sequence of thresholds, extract convergent thresholds and a subsequence with fixed directions of approach and equality conventions. At a fixed reachable likelihood strictly away from a limiting boundary the action eventually stabilizes. At equality the common direction of approach, or the fixed tie convention for an eventually equal boundary, determines the limit action. This holds for every finite history using the same subsequence. The uniform tail from Section~\ref{s2.1-complete-threshold-box-and-uniform-tails} controls both omitted probability and expected duration, so the profiles converge to the appropriate limit test. Almost-sure path convergence alone would not suffice for expectations.

Near a dual maximizer \((\xi^{*},\zeta^{*})\) inside \eqref{eq:supplement:S5}, Section~\ref{s2.4-bellman-verification-against-every-competitor} gives

\[G(\xi,\zeta)=\min_{(c,e_{0},e_{1})\in\mathcal K}
\{c+\xi(e_{0}-\alpha)+\zeta(e_{1}-\alpha)\}.\]

The origin belongs to the convex hull of the slopes \((e_{0}-\alpha ,e_{1}-\alpha )\) active at the maximum. Otherwise strict separation supplies a direction with uniformly positive slope on the compact active set. Inactive profiles with insufficient slope have uniformly positive slack after restricting away from a neighborhood of that set. A sufficiently small step increases every potentially minimizing plane, contradicting maximality. In two dimensions at most three active slopes suffice, by eliminating affinely dependent weights.

Mix these tests once at the start. Their combined errors are exactly \(\alpha\), and summing active equalities gives \(\mathbb E_{0}N=G(\xi^{*},\zeta^{*})=:G^{*}\). Section~\ref{s2.2-separate-arguments-for-risks-and-durations} gives \(\mathbb E_{1}N<212\), whereas \(G^{*}\ge \ell_T >262\). The mixture's worst duration over $D$ is therefore \(G^{*}\). The universal bound and set inclusion yield \(G^{*}\le T_{\mathrm{pair}}\le T_D\le G^{*}\). This proves equality and attainment at the same risk. In addition, the unilateral inequality of Section~\ref{s2.3-universal-lower-bound-and-localization-of-the-dual-maximum} evaluated at \((\xi^{*},\zeta^{*})\) proves \(\mathbb E_{p_{0}}N\ge G^{*}=T\) for every \(\alpha\)-valid resolving integrable pair test, including randomized tests and initial decisions. No numerical gap has been rounded to zero.\unskip\nobreak\hfill$\square$

\subsection{Rational test}
The first two components share the lower threshold \(0.05347\). Their upper
thresholds are \(15.027\) and \(15.042\). The third pair is \((0.05351,15.027)\).
All three tests stop at equality.
The supplied \nolinkurl{revision_post_tit/mixture.json} records their exact weights from the
\nolinkurl{mixture} entry of \nolinkurl{scalar_1e6.json}. Draw one component
at time zero. In that component each one multiplies the likelihood by two
and each zero by \(30/31\). Rational cross multiplication determines the decision.
The profile certificate propagates absorbing and active masses through 6,000
trials at each endpoint. The remaining survival mass bounds each omitted
decision probability, and 600 times that mass bounds omitted duration by
\eqref{eq:supplement:S2} and the residual argument above. Exact mixture
weights and directed upper bounds give each endpoint error at most \(1/20\)
and both endpoint durations at most \(U\) of \eqref{eq:bracket}.
Risk monotonicity and \eqref{eq:supplement:S3} extend these guarantees over
\(D\). The universal lower bound \(\ell_T\) and this feasible upper bound
give the tolerance in \eqref{eq:rational}. The execution uses the first
threshold crossing at any time.

\section*{Reproducibility}
The companion contains the exact tables, rational policy, scalar certificates,
independent checkers and single-detector comparison. The proof map identifies
which claims require computation. No measured data are used.
Supplementary materials and the reproducibility package are available at
\url{https://doi.org/10.5281/zenodo.25238201}.

\section*{Funding and competing interests}
No specific funding was received for this research. The authors declare
no competing interests.

\section*{Disclosure on AI Use}
ChatGPT/Codex assisted in formulating the problem, deriving proofs, finding
and checking certificates, writing software, reviewing sources and drafting
and revising the manuscript. Claude Fable 5.2 assisted with adversarial
inspection of mathematical arguments, code and evidence. These tools do
not provide independent human validation. The authors assume responsibility
for all content.

\clearpage
\bibliographystyle{siamplain}
\bibliography{references}
\end{document}